\documentclass[11pt,letterpaper]{article}
\usepackage[T1]{fontenc}
\usepackage{times}
\usepackage{microtype}
\usepackage[margin=0.8in,top=0.85in,bottom=0.85in,headheight=15pt,headsep=18pt]{geometry}
\usepackage{graphicx}
\usepackage{xcolor}
\definecolor{reportink}{HTML}{162F39}
\definecolor{reportmuted}{HTML}{536574}
\definecolor{fidelityteal}{HTML}{087F83}
\definecolor{fidelitypale}{HTML}{EDF7F6}
\usepackage{booktabs}
\usepackage{array}
\usepackage{amsmath,amssymb,mathtools,amsthm}
\usepackage{algorithm}
\usepackage{algorithmic}
\usepackage[round,authoryear]{natbib}
\usepackage[section]{placeins}
\usepackage{caption}
\usepackage{fancyhdr}
\usepackage{hyperref}
\hypersetup{colorlinks=true,linkcolor=fidelityteal,citecolor=fidelityteal,urlcolor=fidelityteal,pdftitle={Order-Optimal Cosine Similarity Matrix Calibration},pdfauthor={Runsheng Yu and Changyi Ma},bookmarksnumbered=true}
\renewcommand{\headrulewidth}{0pt}
\renewcommand{\footrulewidth}{0pt}
\fancypagestyle{plain}{\fancyhf{}\fancyfoot[R]{\small\sffamily\color{reportmuted}\thepage}\renewcommand{\headrulewidth}{0pt}}
\makeatletter
\renewcommand\section{\@startsection{section}{1}{\z@}{-2.5ex plus -0.6ex minus -0.3ex}{1.1ex plus 0.2ex}{\sffamily\large\bfseries\color{reportink}}}
\renewcommand\subsection{\@startsection{subsection}{2}{\z@}{-2ex plus -0.4ex minus -0.2ex}{0.8ex plus 0.2ex}{\sffamily\normalsize\bfseries\color{reportink}}}
\renewcommand\paragraph{\@startsection{paragraph}{4}{\z@}{1.3ex plus 0.2ex}{-0.7em}{\normalsize\bfseries\color{reportink}}}
\renewcommand\@seccntformat[1]{\textcolor{fidelityteal}{\csname the#1\endcsname}\hspace{0.8em}}
\makeatother
\newsavebox{\reportabstractbox}
\renewenvironment{abstract}{%
\par\begingroup
\setlength{\fboxsep}{8pt}\setlength{\fboxrule}{0.4pt}%
\begin{lrbox}{\reportabstractbox}\begin{minipage}{\dimexpr\linewidth-2\fboxsep-2\fboxrule\relax}
{\centering\sffamily\bfseries\color{fidelityteal}\normalsize Abstract\par}
\vspace{0.55em}\small\setlength{\parskip}{4pt}\ignorespaces
}{%
\par\end{minipage}\end{lrbox}%
\noindent\fcolorbox{fidelityteal!35}{fidelitypale!42}{\usebox{\reportabstractbox}}\par\endgroup
}
\newtheorem{theorem}{Theorem}
\newtheorem{proposition}[theorem]{Proposition}
\newtheorem{lemma}[theorem]{Lemma}
\newtheorem{corollary}[theorem]{Corollary}
\newtheorem*{informaltheorem}{Informal Theorem}
\newcommand{\R}{\mathbb R}
\newcommand{\E}{\mathbb E}
\newcommand{\Ec}{\mathbb E^\circ}
\newcommand{\calE}{\mathcal E_n}
\newcommand{\diag}{\operatorname{diag}}
\newcommand{\Var}{\operatorname{Var}}

\newcommand{\one}{\mathbf{1}}
\begin{document}
\thispagestyle{plain}
\vspace{0.5em}
{\color{fidelityteal!45}\rule{\linewidth}{0.5pt}}\par
\vspace{1.15em}
{\centering\rmfamily\mdseries\scshape\fontsize{17}{21}\selectfont Order-Optimal Cosine Similarity Matrix Calibration\par}
\vspace{0.9em}
{\centering\rmfamily\bfseries\normalsize Runsheng Yu\textsuperscript{1}\qquad Changyi Ma\textsuperscript{2,*}\par}
{\centering\small
\textsuperscript{1}The Hong Kong University of Science and Technology\qquad
\textsuperscript{2}Jilin University\par
\href{mailto:runshengyu@gmail.com}{runshengyu@gmail.com}\qquad
\href{mailto:changyima@jlu.edu.cn}{changyima@jlu.edu.cn}\par
\textsuperscript{*}Corresponding author\par}

\medskip
\begin{abstract}
How many shared features are needed to estimate a matrix of cosine similarities? We observe the cosine scores computed after feature erasure and the corresponding masks. Each object is normalized by its observed norm. For \(n\) objects, let \(B\) bound the fraction of energy in any coordinate and let \(q\) be the unknown retention probability. With independent object masks and pairwise independent coordinates within each mask, we prove that the minimax mean squared error per entry is of order
\((1-q)\min\{1,B/q^2,(B+\sqrt{B/n})/q\}\).
The constants are universal, including when \(n\) grows and \(q\) vanishes. For flat objects in \(d\) dimensions with \(q\to0\), consistency holds exactly when \(dq\to\infty\) and \(ndq^2\to\infty\). Thus most pairs may share no observed coordinate, yet the full matrix can be estimated consistently. The estimator divides off-diagonal scores by the empirical retention rate and projects onto the correlation matrices. The lower bound holds even with the retained features and the true retention probability. The same estimator attains the minimax rates \(\Theta(1-q)\) under arbitrary within-object dependence and \(\Theta(\min\{1,(sB)^2\})\) under at most \(s\) adversarial erasures per object. Random-model risks condition on positive observed norms.
\end{abstract}

\section{Introduction}
\label{sec:intro}
Pairwise similarity scores are basic inputs to retrieval \citep{salton1975vector} and clustering \citep{luxburg2007tutorial}. Missing features distort these scores and can affect downstream decisions. Similarity matrix calibration seeks to recover the complete-data similarities by adjusting the matrix computed from the available features \citep{li2015jaccard,li2020scalable}.

Cosine matrices are positive semidefinite (PSD) with unit diagonal. Prior calibration methods use these constraints to obtain relative-error or optimization guarantees \citep{li2015jaccard,li2020scalable,yu2023online,ma2024fast,ma2026similarity}. Spectral correction also gives probabilistic error improvements for inner product matrices \citep{yu2025eigenvalue}. To our knowledge, cosine SMC lacks a statistical estimation-error rate with matching minimax bounds.

Under per-object normalization, we set missing coordinates to zero and divide each object by its observed norm. The resulting matrix is already PSD with unit diagonal, but its scores can be systematically attenuated. For two identical flat vectors with independent retention probability \(q\), the numerator approaches \(q^2\) and the denominator approaches \(q\), so the observed cosine approaches \(q\) although the true cosine is one.

Estimating a whole matrix can be easier per entry than estimating a single pair when few features are observed. For flat objects in \(d\) dimensions, two objects share \(dq^2\) coordinates on average before conditioning. Consider \(q=d^{-2/3}\) and \(n=d\). The expected overlap of a pair tends to zero, so an estimator using only two objects faces a constant worst-case error. Yet the minimax mean squared error per entry of the full matrix is of order \(d^{-1/3}\). The other objects supply information through the requirement that all scores come from a common Gram matrix.

Our method uses only the observed cosine matrix and the missingness flags. It divides the off-diagonal scores by the empirical retention rate and projects the result onto the correlation matrices (Algorithm~\ref{alg:calibration}). Projection is essential to our analysis of sparse observations. It limits the effect of errors that can be large on individual pairs but have little correlation with any feasible matrix.

\subsection{Our results}
Table~\ref{tab:related-rates} summarizes the matching minimax upper and lower bounds under three feature-erasure mechanisms. Throughout, \(B\) bounds the fraction of an object's energy in any coordinate, \(q\) is the marginal retention probability, and loss is mean squared error per matrix entry. The random-model risks are conditional on positive observed norms.

\begin{table}[H]
\noindent\begin{minipage}[t]{.51\linewidth}
\vspace{0pt}
\caption{Minimax rate optimality under feature erasure.}
\label{tab:related-rates}
{\small
\setlength{\tabcolsep}{2pt}
\renewcommand{\arraystretch}{1.3}
\begin{tabular*}{\linewidth}{@{\extracolsep{\fill}}lcc@{}}
\toprule
\textbf{Erasure model} & \textbf{Prior work} & \textbf{Minimax rate} \\
\midrule
Pairwise independent & NA & \(\Theta(\mathcal R_n(B,q))\) \\
Dependent & NA & \(\Theta(1-q)\) \\
Adversarial & NA & \(\Theta(\min\{1,(sB)^2\})\) \\
\bottomrule
\end{tabular*}\par}
\end{minipage}\hfill
\begin{minipage}[t]{.45\linewidth}
\vspace{0pt}
{\footnotesize\raggedright
Algorithm~\ref{alg:calibration} attains all three rates. The observed matrix \(S^0\) also attains the last two. The first informal theorem gives the formula for \(\mathcal R_n(B,q)\). NA means the cited calibration methods provide no minimax rate for that model.\par}
\end{minipage}
\end{table}

\begin{informaltheorem}[Random erasures]
Suppose masks are independent across objects, and coordinates within each mask are pairwise independent with common retention \(0<q\le1\). The minimax risk is \(\Theta(\mathcal R_n(B,q))\), where
\[
 \mathcal R_n(B,q)=(1-q)\min\left\{1,\ \frac{B}{q^2},\
       \frac{B+\sqrt{B/n}}{q}\right\}.
\]
The constants are independent of \(n,d,B,q\). Algorithm~\ref{alg:calibration} attains the rate without knowing \(B\) or \(q\). Even access to all retained features and the true \(q\) preserves the lower bound. See Theorem~\ref{thm:main}.
\end{informaltheorem}

For \(q\) bounded away from zero this gives order \(B(1-q)\). At low retention the term \(\sqrt{B/n}/q\) explains when additional objects improve accuracy. Once \(n\ge 1/B\), the risk is of order \((1-q)\min\{1,B/q\}\).

\begin{informaltheorem}[Dependent erasures]
With independent masks across objects but arbitrary dependence within each object, the worst case over mask laws with marginal retention \(q\) satisfies
\[
 R_{\rm marg}(B,q)=\Theta(1-q).
\]
Algorithm~\ref{alg:calibration} and \(S^0\) both attain this rate. The lower bound holds even for flat objects with rank-at-most-two targets, so energy dispersion alone cannot ensure vanishing error under arbitrary dependence. See Theorem~\ref{thm:marg}.
\end{informaltheorem}

\begin{informaltheorem}[Adversarial erasures]
If an adversary may erase at most \(s\) coordinates per object, while keeping every observed norm positive, then
\[
 R_{\rm adv}(B,s)=\Theta\bigl(\min\{1,(sB)^2\}\bigr).
\]
Algorithm~\ref{alg:calibration} and \(S^0\) both attain this rate. The lower bound already holds for rank-at-most-two targets under a fixed common mask, even when masks and retained values are revealed. See Theorem~\ref{thm:adv}.
\end{informaltheorem}

\section{Related work}
Similarity-matrix calibration includes Jaccard projection \citep{li2015jaccard}, scalable affinity calibration \citep{li2020scalable}, online correction \citep{yu2023online}, incomplete-query calibration \citep{ma2024fast}, and low-rank cosine fitting \citep{ma2026similarity}. These methods provide relative-error or optimization guarantees. \citet{yu2025eigenvalue} studies inner product matrices, proving spectral recovery and probabilistic error improvements for i.i.d.\ data. Related methods complete kernels through semidefinite programming \citep{graepel2002kernel} or auxiliary information \citep{tsuda2003kernel}, repair metrics for incomplete-data embeddings \citep{gilbert2018missing}, or learn multi-scale row and column affinities \citep{zhang2022affinities}. Table~\ref{tab:related-rates} gives the minimax rate under each erasure model and the estimator that attains it. Incomplete-data covariance theory \citep{lounici2014covariance,cai2016minimax,pavez2021covariance} targets population covariance.

Classical matrix completion observes exact entries of a low-rank target \citep{candes2009exact,recht2011simpler}. Under standard subspace incoherence \(\mu\), \citet[Theorem~1]{yan2026optimal} prove high-probability exact recovery of a fixed rank-\(r\) matrix from \(O(\mu nr\log n)\) uniform entry samples by nuclear norm minimization. Feature erasure instead perturbs the cosine scores themselves. A connection arises at rank one, where the signs of nonzero scores reveal exact target entries (Appendix~\ref{app:overlap}).

\section{Problem setup}
\label{sec:model}
Let \(U=[u_1,\ldots,u_n]\in\R^{d\times n}\) contain \(n\ge2\) fixed objects with \(d\ge2\) features each. We assume \(\|u_j\|_2=1\), since multiplying a complete object by a positive scalar preserves every cosine after masking. The target matrix is \(S^\star=U^\top U\).

In the random model, a binary mask \(\omega_j\) selects the observed coordinates of object \(j\). The masks are independent across objects and independent of \(U\).
Each feature has the same unknown marginal retention probability \(q\in(0,1]\), and indicators within an object are pairwise independent. Independent Bernoulli erasure is a standard missing-completely-at-random model \citep{lounici2014covariance}. Broader observation models appear in \citet{cai2016minimax,pavez2021covariance}. Pairwise independence permits higher-order dependence, such as uniform even-parity masks when \(d\ge3\) and \(q=1/2\). Write
\begin{equation}
 z_j=\omega_j\odot u_j,\quad h_j=\|z_j\|_2^2,\quad
 S^0_{ij}=\frac{z_i^\top z_j}{\sqrt{h_i h_j}} .
 \label{eq:obs}
\end{equation}
The calibrator receives only \(S^0\) and the missingness flags \(\Omega=[\omega_1,\ldots,\omega_n]\). Both \(S^0\) and \(S^\star\) have unit diagonal whenever the scores in \eqref{eq:obs} are defined.

We consider observations conditional on \(\mathcal N=\{\min_j h_j>0\}\), so all observed cosines are defined.

For \(1/d\le B\le1\), define the coordinate-energy class
\begin{equation}
 \mathcal U(B)=\{U:\|u_j\|_2=1,\ \max_{\ell,j}u_{\ell j}^2\le B\}.
 \label{eq:class}
\end{equation}
This energy assumption implies at least \(1/B\) nonzero coordinates per object. Equal energy on \(m\) active coordinates gives \(B=1/m\), regardless of appended zeros. Flat vectors have \(B=1/d\). Thus \(B\) measures energy dispersion beyond ambient dimension.

The role of this condition is visible in the observed energy \(h_j\). Under the unconditioned mask law, pairwise independence gives
\begin{equation}
 \Var(h_j)=q(1-q)\sum_{\ell}u_{\ell j}^4
          \le q(1-q)B.
 \label{eq:energy-variance}
\end{equation}
A small \(B\) limits both the variance of each observed energy and the influence of a single shared coordinate on a cosine. Rank constrains relations among objects, while energy dispersion constrains coordinates within each object. Identical objects can still have concentrated energy.

We measure error by the mean squared difference across all matrix entries,
\begin{equation}
 L(H,S^\star)=n^{-2}\|H-S^\star\|_F^2 .
 \label{eq:loss}
\end{equation}
Every object is fixed before masking. Write \(\Ec=\E[\,\cdot\mid\mathcal N]\). The minimax risk is
\begin{equation}
 R_n(B,q)=\inf_H\,\sup_{U\in\mathcal U(B)}
       \Ec L\bigl(H(S^0,\Omega),U^\top U\bigr).
 \label{eq:risk}
\end{equation}
The risk is evaluated at each \(q\) for a fixed mask law. The supremum ranges over complete datasets and the infimum over all matrix-valued estimators. One rule attains the rate simultaneously for every admissible law and every \(q\).

\section{Calibration method}
\label{sec:method}
Let \(\calE=\{H=H^\top:H\succeq0,\ \diag H=\one\}\), and let \(\Pi_{\calE}\) denote nearest-point projection in Frobenius norm. For \(0<t\le1\), write
\begin{equation}
 A(t)=I+(S^0-I)/t,\qquad \widehat S(t)=\Pi_{\calE}(A(t)),\qquad
 \widehat S=\widehat S(\widehat q),\quad
 \widehat q=\frac{1}{nd}\sum_{\ell,j}\omega_{\ell j}.
 \label{eq:map}
\end{equation}
Positive observed norms imply that every column contains at least one retained coordinate. Thus \(\widehat q\ge1/d\) automatically.

\begin{algorithm}[t]
\caption{Order-Optimal Cosine Similarity Matrix Calibration}
\label{alg:calibration}
\begin{algorithmic}[1]
\REQUIRE Observed cosine matrix \(S^0\) and masks \(\Omega\in\{0,1\}^{d\times n}\).
\ENSURE A calibrated correlation matrix \(\widehat S\).
\STATE \textbf{Estimate retention} by \(\widehat q\gets (nd)^{-1}\sum_{\ell,j}\omega_{\ell j}\).
\STATE \textbf{Correct attenuation} by setting
\(\widehat A\gets I+(S^0-I)/\widehat q\).
\STATE \textbf{Project} onto the correlation matrices by computing
\[
 \widehat S\gets
 \underset{H=H^\top,\ H\succeq0,\ \diag H=\one}
 {\operatorname{argmin}}\ \|H-\widehat A\|_F^2.
\]
\STATE \textbf{Return} \(\widehat S\).
\end{algorithmic}
\end{algorithm}

\subsection{Estimating the retention probability}
The empirical retention rate can be biased after conditioning on positive norms. Its relative mean squared error is at most \(2(1-q)/(dq)\) when \(B(1-q)\le q\) (Lemma~\ref{lem:sensitivity}). This is small enough to use the same masks for estimating retention and calibrating the scores.

\subsection{Affine correction}
Before conditioning, the expected masked inner product for two distinct objects is \(q^2S^\star_{ij}\), since both masks must retain a coordinate for it to contribute. Each observed squared norm has mean \(q\). When the numerator and norms concentrate around their means, the observed cosine is close to \(qS^\star_{ij}\). Dividing by the estimated retention rate corrects this attenuation. At \(q=1/2\), for example, rescaling brings the observed cosine of two identical high-dimensional flat objects from about \(1/2\) back to one. The diagonal stays at one because self-similarities are already exact.

When \(q\) is small, the few pairs that share a coordinate can have very large corrected scores. The next step exploits the relations among pairs to control their collective error.

\subsection{Correlation projection}
Rescaling can produce scores outside \([-1,1]\) or negative eigenvalues. Projection returns the nearest PSD matrix with unit diagonal. Since the true cosine matrix lies in this convex set, projection cannot increase the Frobenius error relative to \(\widehat A=A(\widehat q)\), preserving the benefit of attenuation correction. Projecting \(S^0\) alone would leave it unchanged, since \(S^0\in\calE\).

The closed convex set \(\calE\) has a unique Frobenius projection. Corrected alternating projections \citep{higham2002nearest} and Newton methods \citep{qi2006newton,borsdorf2010newton} compute it. Counting masks costs \(O(nd)\), and forming \(\widehat A\) costs \(O(n^2)\). Dense alternating projections require an eigendecomposition per iteration.

For any realization, the projection inequality gives
\begin{align}
 \|\widehat S(t)-S^\star\|_F^2
 \le \|A(t)-S^\star\|_F^2-\|A(t)-\widehat S(t)\|_F^2.
 \label{eq:pyth}
\end{align}
This follows from \(S^\star\in\calE\) and \(\langle A(t)-\widehat S(t),S^\star-\widehat S(t)\rangle\le0\). It holds for the estimated \(t=\widehat q\) as well as the oracle \(t=q\).

\section{Minimax analysis}
\label{sec:theory}
We derive matching upper and lower bounds for random, dependent, and adversarial erasures under the setup of Section~\ref{sec:model}.

\subsection{Random erasures}
\label{sec:random}
For \(n,d\ge2\), \(1/d\le B\le1\), and \(0<q\le1\), define
\begin{equation}
 \mathcal R_n(B,q)=(1-q)\min\left\{1,\ \frac{B}{q^2},\
                   \frac{B+\sqrt{B/n}}{q}\right\}.
 \label{eq:rate}
\end{equation}
The three terms come from bounded loss under erasure, estimation of individual pairs, and joint estimation under the correlation constraint.

\begin{theorem}[Joint minimax rate]\label{thm:main}
There are universal constants \(0<c<C<\infty\) such that, for every \(n,d,B,q\) above and every mask law in Section~\ref{sec:model},
\begin{equation}
 c\,\mathcal R_n(B,q)\ \le\ R_n(B,q)
 \ \le\ \sup_{U\in\mathcal U(B)}\Ec L(\widehat S,S^\star)
 \ \le\ C\,\mathcal R_n(B,q).
 \label{eq:main}
\end{equation}
The lower bound holds even if the estimator also receives \(q\) and all retained features. The upper bound holds for Algorithm~\ref{alg:calibration} with no tuning parameters.
\end{theorem}

\paragraph{When does the number of objects matter?}
If \(q\) is bounded below, \(\mathcal R_n(B,q)\asymp B(1-q)\) with constants depending only on that lower bound. As \(q\) decreases, the bound for individual pairs can become uninformative. When the joint term is the smallest and \(n\le1/B\), the rate scales as \(1/\sqrt n\) with the number of objects. For \(n\ge 1/B\), the risk is within a constant factor of \((1-q)\min\{1,B/q\}\). This last term reflects uncertainty in an individual object's missing coordinates even with many reference objects.

\begin{corollary}[Consistency at vanishing retention]\label{cor:flat}
For \(q\to0\), the minimax risk tends to zero if and only if
\[
 q/B\longrightarrow\infty \qquad\text{and}\qquad nq^2/B\longrightarrow\infty .
\]
For flat objects, \(B=1/d\), these conditions become \(dq\to\infty\) and \(ndq^2\to\infty\).
\end{corollary}
\begin{proof}
The last term inside the minimum in \eqref{eq:rate} is \(B/q+\sqrt{B/(nq^2)}\), giving sufficiency. If either \(q/B\) or \(nq^2/B\) stays bounded along a subsequence, this term stays bounded away from zero. The same holds for \(B/q^2\), since \(q^2/B\le\min\{q/B,nq^2/B\}\).
\end{proof}

\subsubsection{Why projection improves the bound}
The empirical retention rate introduces a small perturbation even though it uses the same masks as the observed scores. First take \(q\) as given. Write \(y_i=z_i/\sqrt{h_i}\) and \(e_i=y_i/\sqrt q-u_i\). For \(i\ne j\),
\begin{equation}
 A(q)_{ij}-S^\star_{ij}=u_i^\top e_j+e_i^\top u_j+e_i^\top e_j.
 \label{eq:decomp}
\end{equation}
Each of the first two terms has mean square \(O(B(1-q)/q)\) in the informative regime \(B(1-q)\le q\). The last term is more difficult. Squaring each entry separately gives a risk bound of order \(B(1-q)/q^2\).

To see what projection adds, let \(M\) contain the off-diagonal entries \(e_i^\top e_j\), with zero diagonal, and let \(F\) contain the two linear terms, also with zero diagonal. Put \(\Delta=\widehat S(q)-S^\star\). Projection optimality gives
\begin{equation}
 \|\Delta\|_F^2\le \langle F,\Delta\rangle_F+\langle M,\Delta\rangle_F
 \le \|F\|_F\|\Delta\|_F+2\sup_{H\in\calE}|\langle M,H\rangle_F|.
 \label{eq:joint-projection}
\end{equation}
The last inequality uses feasibility of both matrices in \(\Delta\). Gaussian sign rounding reduces the supremum to a maximum over signs. Independence across objects then bounds its expectation, after division by \(n^2\), by a constant times \((1-q)(B+\sqrt{B/n})/q\). Appendix~\ref{app:upper} proves the moment and projection bounds. This argument allows arbitrary higher-order dependence within each mask.

\subsubsection{Why the rate cannot be improved}
Two families of datasets give complementary lower bounds. In the first, repeated reference objects make the unknown mean sign of each remaining object affect many entries (Figure~\ref{fig:hidden-sign}). This gives a term of order \((1-q)\min\{1,B/q\}\). In the second, coordinate signs come from correlated Gaussian vectors. Each nonreference object carries a vector of unknown signs describing its similarities to groups of references. A single observed coordinate in one object has the same distribution for every sign choice. Only observations shared across objects can distinguish the alternatives. Varying the number of groups gives both the pairwise and the \(n\)-dependent terms. Appendix~\ref{app:lower} combines the two constructions.

\subsubsection{A concrete separation from the observed scores}
\label{sec:finite}
Take \(n\) identical flat objects, \(u_j=d^{-1/2}\one\), with independent Bernoulli retention at fixed \(q\in(0,1)\). For fixed \(n\), every off-diagonal numerator converges in probability to \(q^2\) and every observed squared norm to \(q\). Thus \(S^0_{ij}\to q\) for \(i\ne j\), although \(S^\star_{ij}=1\). All objects survive with probability tending to one. Boundedness of the scores and the pairwise bound in Appendix~\ref{app:upper} give
\begin{equation}
 \lim_{d\to\infty}\Ec L(S^0,S^\star)=(1-1/n)(1-q)^2,\qquad
 \Ec L(\widehat S,S^\star)\le \frac{32(1-q)}{dq^2}\longrightarrow0.
 \label{eq:dense}
\end{equation}
For example, at \(n=2\) and \(q=1/2\), the observed matrix has limiting risk \(1/8\).

\paragraph{What projection contributes at low retention.}
Keep the identical flat objects and take \(n=d\), \(q=d^{-2/3}\). Let \(\pi=1-(1-q)^d\). Conditional on survival, the probability that a given pair shares any observed coordinate is at most \(dq^2/\pi^2=o(1)\). Without overlap, both \(S^0_{ij}\) and \(A(\widehat q)_{ij}\) are zero while \(S^\star_{ij}=1\). Thus even clipping the corrected entries to \([-1,1]\) leaves mean squared error at least \((1-1/n)(1-dq^2/\pi^2)=1-o(1)\). After projection, Theorem~\ref{thm:main} bounds the error by \(O(d^{-1/3})\).

\subsection{Dependent erasures}
\label{sec:dependent}
We now allow features within an object to disappear together while retaining independence across objects.
Let \(\mathcal P(q)\) contain all data-independent mask laws with independent object masks and marginal retention \(q\) for every coordinate. Each object's indicators may have any joint distribution. Define \(R_{\rm marg}(B,q)\) as in \eqref{eq:risk}, allowing the estimator to know \(q\) and taking the supremum over both \(U\in\mathcal U(B)\) and \(P\in\mathcal P(q)\). Each risk is conditional on positive observed norms.

\begin{theorem}[Marginal retention alone]\label{thm:marg}
For \(n,d\ge2\), \(1/d\le B\le1\) and \(0<q\le1\),
\[
 (1-q)/18\ \le\ R_{\rm marg}(B,q)\ \le\ 8(1-q).
\]
The worst-case risk is at most \(8(1-q)\) for \(S^0\) and \(18(1-q)\) for Algorithm~\ref{alg:calibration}. The lower bound already holds for flat vectors with a target of rank at most two.
\end{theorem}

To control the calibrated estimator, first fix any mask and set \(H=\widehat S(t)\), \(0<t\le1\). Since \(S^0=tA(t)+(1-t)I\) is feasible, projection gives \(\langle H-A(t),H-S^0\rangle\le0\). Taking the inner product of \(H-S^0=t(H-A(t))+(1-t)(H-I)\) with \(H-S^0\) and applying Cauchy--Schwarz yields
\begin{equation}
 \frac{\|H-S^0\|_F}{n}
 \le (1-t)\frac{\|H-I\|_F}{n}\le 1-t .
 \label{eq:mask-displacement}
\end{equation}
The last inequality uses the unit diagonal and bounded entries of \(H\). For Algorithm~\ref{alg:calibration}, \(1-t=1-\widehat q\), the observed fraction of erased coordinates.

Let \(D_j=d^{-1}\sum_\ell(1-\omega_{\ell j})\). Its unconditional mean is \(1-q\). Object independence and \(\Pr(h_j>0)\ge q\) give
\(\Ec D_j=\E[D_j\mid h_j>0]\le\min\{1,(1-q)/q\}\le2(1-q)\).
Thus \(\Ec(1-\widehat q)^2\le\Ec(1-\widehat q)\le2(1-q)\). Combining \eqref{eq:mask-displacement} with the bound for \(S^0\) by the \(L^2\) triangle inequality gives \(\Ec L(\widehat S,S^\star)\le(\sqrt8+\sqrt2)^2(1-q)=18(1-q)\).

For even \(d\), split the coordinates into two equal blocks and let each object retain just one block with equal probability. Compare a flat reference vector to an object that agrees on the first block and has one unknown sign on the second. Its true cosine is either zero or one. Whenever this object retains only the first block, its sign is hidden from even an estimator that sees every retained feature. Appendix~\ref{app:dependent} proves the uniform statement and treats general \(q\).

\subsection{Adversarial erasures}
\label{sec:adversarial}
An adversary may inspect the complete matrix \(U\) and erase up to \(s\) coordinates in each column, coordinating its choices across objects. Retained coordinates keep their original values. Write \(\mathcal M_s(U)\) for masks obeying this budget and leaving every observed norm positive. The estimator receives \(S^0\), the masks, and the budget. Define
\begin{align*}
 R_{\rm adv}(B,s)
 &=\inf_H\sup_{U\in\mathcal U(B)}
       \sup_{\omega\in\mathcal M_s(U)}\\
 &\qquad L\bigl(H(S^0,\omega,s),U^\top U\bigr).
\end{align*}
This loss takes a worst case over the masks. Randomization by the estimator cannot reduce it under squared loss, since taking the estimator's mean weakly reduces risk at each fixed input.

\begin{theorem}[Budgeted adversarial erasures]\label{thm:adv}
For \(n,d\ge2\), \(1/d\le B\le1\), and integer \(0\le s\le d\), let \(r=\min\{1,(sB)^2\}\). Then
\[
 r/9\ \le\ R_{\rm adv}(B,s)\ \le\ 9r.
\]
The input matrix \(S^0\) attains the upper bound, and Algorithm~\ref{alg:calibration} has worst-case loss at most \(16r\). A single fixed mask common to all columns gives the lower bound even for rank-at-most-two targets and even if the masks and retained feature values are revealed.
\end{theorem}

The upper bound is deterministic. Each erased coordinate changes an object's energy by at most \(B\) and a pair's inner product by at most \(B\), giving an error of at most \(3sB\) in each cosine. For Algorithm~\ref{alg:calibration}, \eqref{eq:mask-displacement} gives \(n^{-1}\|\widehat S-S^0\|_F\le1-\widehat q\le s/d\le sB\). The triangle inequality therefore bounds its root loss by \(4sB\), and bounded correlation entries also bound its loss by four. The lower bound uses two datasets that agree on all retained coordinates. Their signs on a common erased block produce different true cosines on a fixed fraction of the entries. Appendix~\ref{app:adversarial} gives the two-point construction.

For flat vectors \(B=1/d\), erasing up to a fraction \(\varepsilon=s/d\) of each object gives worst-case squared error of order \(\varepsilon^2\). Independent Bernoulli erasures with mean fraction \(\varepsilon=1-q\) give minimax expected squared error of order \(\varepsilon/d\) for \(q\) bounded below. The adversarial bound takes a supremum over every admissible mask, whereas the random bound averages over its specified law. Without any erasure budget beyond positive observed norms, the adversarial risk is of constant order, even for flat vectors.

\section{Discussion}
Algorithm~\ref{alg:calibration} attains the minimax rate in all three regimes. Under dependent and adversarial erasures, \(S^0\) also attains the optimal order.

When the objects are flat and \(q\to0\), Corollary~\ref{cor:flat} separates the number of features retained per object from the number shared with the collection. With an effective support size \(1/B\), adding objects can help until \(n\) reaches order \(1/B\). Estimating the retention probability from the masks incurs at most the single-object term in the rate. Calibration from \(S^0\) alone with unknown \(q\), and guarantees for individual scores or retrieval rankings, remain open.

At rank one, a different estimator recovers the target exactly whenever the graph of nonzero observed cosines is connected. Appendix~\ref{app:overlap} gives the exact fixed-mask minimax loss and a random-mask risk bound that decays exponentially in \(n\) for fixed \(q>0\). A nuclear norm penalty on our correlation-matrix projection would be constant because every feasible \(H\) satisfies \(\|H\|_*=\operatorname{tr}H=n\).

\section*{AI Disclosure Statement}
OpenAI Codex assisted with developing the mathematical arguments and drafting the manuscript.

\bibliography{references}
\bibliographystyle{plainnat}

\clearpage
\appendix
\noindent{\sffamily\bfseries\color{fidelityteal}\large APPENDIX}\par\vspace{0.8em}
\section{Upper bound for the joint minimax rate}
\label{app:upper}
Write \(a=(1-q)/q\), \(\tau=Ba\), and \(b=\tau/q\). We prove separate bounds of order \(1-q\), \(b\), and \(\tau+a\sqrt{B/n}\) for the same estimator. The first follows directly from Theorem~\ref{thm:marg}, whose proof uses only marginal retention. For the other two, it suffices to treat \(\tau\le1\), since the loss is bounded by four.

\subsection{Conditioning and estimating retention}
Set \(E_i=\{h_i>0\}\), \(\pi_i=\Pr(E_i)\), and \(c_0=1+\tau\le2\). Conditioning on \(\mathcal N=\bigcap_i E_i\) preserves independence across objects. A nonnegative statistic of column \(i\) has conditional expectation at most \(1/\pi_i\) times its unconditional expectation. By Cauchy--Schwarz and \eqref{eq:energy-variance},
\[
 \pi_i\ge\frac{(\E h_i)^2}{\E h_i^2}\ge\frac{1}{1+\tau}.
\]
We use pairwise independence only under the unconditional law.

\begin{lemma}[Cost of empirical rescaling]\label{lem:sensitivity}
For \(\tau\le1\),
\[
 \Ec L(\widehat S,\widehat S(q))\le
 \frac{\Ec(\widehat q-q)^2}{q^2}
 \le\frac{c_0(1-q)}{dq}\le c_0\tau .
\]
\end{lemma}
\begin{proof}
The mean of the \(d\) flags in each column has unconditional mean \(q\) and variance \(q(1-q)/d\). Condition on that column's survival, then apply Jensen's inequality to the mean over columns to obtain the second bound. For \(t\ge s>0\), let \(H_t=\widehat S(t)\) and \(D=H_t-H_s\). Multiply the projection inequalities with the other solution as comparator by \(t\) and \(s\), respectively. Adding them and using \(t(A(t)-I)=s(A(s)-I)=S^0-I\) gives
\[
 t\|D\|_F^2\le(s-t)\langle H_s-I,D\rangle_F
 \le |t-s|n\|D\|_F .
\]
Thus \(\|H_t-H_s\|_F/n\le |t-s|/\max\{t,s\}\) in either order. Apply this to \(q\) and \(\widehat q\) on each realization.
\end{proof}

\subsection{Directional moments without inverse observed norms}
For each column define
\[
 V_i=\frac{y_i}{\sqrt q},\quad X_i=\frac{z_i}{q}-u_i,\quad
 r_i=\frac{h_i}{q},\quad W_i=(1-\sqrt{r_i})V_i,\quad e_i=X_i+W_i.
\]
For a fixed unit vector \(v\), put \(Z_i(v)=\|\omega_i\odot v\|_2^2/q\). Since \(y_i\) is a unit vector supported on retained coordinates, \(|v^\top V_i|^2\le Z_i(v)\). Before conditioning, \(Z_i(v)\) has mean one and variance \(a\sum_\ell v_\ell^4\). Pairwise independence gives \(\E X_iX_i^\top=a\,\mathrm{diag}(u_{\ell i}^2)\). In particular,
\begin{equation}
 \Ec(v^\top X_i)^2\le c_0\tau,\quad
 \Ec(v^\top V_i)^2\le c_0,\quad
 \Ec(1-r_i)^2\le c_0\tau,\quad
 \Ec\|W_i\|_2^2\le c_0 b .
 \label{eq:column-moments}
\end{equation}
The last bound uses \((1-\sqrt r)^2\le(1-r)^2\) and \(\|V_i\|_2^2=1/q\).

\begin{lemma}[Three moments of the normalized error]\label{lem:directions}
Uniformly over the class and all column indices,
\[
 \sup_{\|v\|_2=1}\Ec|v^\top e_i|\le 4\sqrt{\tau},\qquad
 \Ec\|e_i\|_2^2\le3a,\qquad
 \Ec(u_j^\top e_i)^2\le12\tau.
\]
\end{lemma}
\begin{proof}
Cauchy--Schwarz in the definition of \(W_i\) and \eqref{eq:column-moments} give the first bound, with coefficient \(\sqrt{c_0}+c_0\). For the second, \(u_i^\top V_i=\sqrt{r_i}\) and \(\Ec r_i=1/\pi_i\ge1\), so
\[
 \Ec\|e_i\|_2^2=a+\Ec(1-\sqrt{r_i})^2+1-\Ec r_i\le a+c_0\tau .
\]
For the third bound, \(Z=Z_i(u_j)\) has unconditional variance at most \(\tau\). Since \((1-\sqrt r)^2\le |1-r|\) for \(r\ge0\),
\[
 |u_j^\top W_i|^2\le (1-\sqrt{r_i})^2Z
 \le (1-r_i)^2+|1-r_i||Z-1|.
\]
Taking conditional expectations gives at most \(2c_0\tau\). Adding the \(X_i\) contribution by \((x+y)^2\le2x^2+2y^2\) proves the claim.
\end{proof}

\subsection{The individual-pair bound}
If \(b\ge1/8\), bounded loss gives the bound \(32b\). Otherwise \(c_0\le9/8\). For \(i\ne j\),
\[
 A(q)_{ij}-S^\star_{ij}
 =X_i^\top V_j+W_i^\top V_j+u_i^\top X_j+u_i^\top W_j.
\]
The conditional second moments of these four terms are at most \(c_0b,c_0^2b,c_0\tau,c_0b\), respectively. For the first two bounds, condition on the other column in \eqref{eq:column-moments}, using \(\|V_j\|_2^2=1/q\) for the first. The diagonal error vanishes. The triangle inequality in \(L^2\), projection \eqref{eq:pyth}, and Lemma~\ref{lem:sensitivity} yield
\begin{equation}
 \Ec L(\widehat S,S^\star)\le (4\sqrt{c_0}+c_0)^2 b\le32b .
 \label{eq:pair}
\end{equation}

\subsection{Joint control of quadratic errors}
We first give the sign reduction used in the proof. This is a symmetric version of the comparison underlying Grothendieck's inequality \citep{alon2006cut}. For any real \(M\),
\begin{equation}
 \sup_{H\in\calE}|\langle M,H\rangle_F|
 \le \sinh(\pi/2)\max_{s\in\{-1,1\}^n}|s^\top M s|.
 \label{eq:rounding}
\end{equation}
Indeed, let \(s\) be the componentwise signs of a centered Gaussian vector with covariance \(H\). For two unit vectors forming an angle \(\beta\), a uniformly oriented separating hyperplane through the origin gives opposite signs with probability \(\beta/\pi\), by rotational symmetry in their span. Hence \(P=\E ss^\top=(2/\pi)\arcsin[H]\), with entrywise functions. Every entrywise integer power \(P^{\circ k}\), \(k\ge1\), is the mean of \(rr^\top\) for the entrywise product \(r\) of \(k\) independent copies of \(s\). Expanding \(H=\sin[(\pi/2)P]\) and summing absolute coefficients proves \eqref{eq:rounding}.

\begin{lemma}[Quadratic error over sign choices]\label{lem:quadratic}
Let \(e_i\) be independent random vectors with \(\E\|e_i\|_2^2\le T\) and \(\E|v^\top e_i|\le L_1\|v\|_2\) for each fixed \(v\). Set \(M_{ij}=e_i^\top e_j\) for \(i\ne j\), \(M_{ii}=0\). Then
\[
 \E\max_{s\in\{-1,1\}^n}|s^\top M s|
 \le 4n^2 L_1^2+16nL_1\sqrt{nT}.
\]
\end{lemma}
\begin{proof}
For a deterministic compact set \(\mathcal V\) and a set of indices \(D\), independent uniform signs \(\xi_i\) give
\begin{equation}
 \E\sup_{v\in\mathcal V}\sum_{i\in D}|v^\top e_i|
 \le |D|L_1\sup_{v\in\mathcal V}\|v\|_2
 +2\E\sup_{v\in\mathcal V}v^\top\sum_{i\in D}\xi_i e_i .
 \label{eq:contraction}
\end{equation}
To verify this, subtract the means and bound the expected supremum of the centered sum by replacing each mean with an independent copy inside the supremum. Swapping each pair of copies independently inserts the signs \(\xi_i\). Separating the two sums gives twice the expected supremum of \(\sum_i\xi_i|v^\top e_i|\). To remove one absolute value at a time, denote the other terms by \(a_v\). Twice the sign average of \(\sup_v(a_v+\xi |b_v|)\) is
\[
 \sup_{v,w}(a_v+a_w+|b_v|-|b_w|)
 \le\sup_{v,w}(a_v+a_w+|b_v-b_w|)
 =\sup_{v,w}(a_v+a_w+b_v-b_w).
\]
The last equality interchanges \(v,w\) when needed. This proves \eqref{eq:contraction}.

Independently partition the indices into \(I,J\) by fair coin flips. Each ordered pair of distinct indices lies in \(I\times J\) with probability \(1/4\). Taking the maximum after averaging over partitions costs at most four times the expected maximum on the rectangle. For a fixed partition let \(\mathcal V_I=\{\sum_{i\in I}s_i e_i:s_i=\pm1\}\). Maximizing over signs on \(J\) gives \(\sup_{v\in\mathcal V_I}\sum_{j\in J}|v^\top e_j|\). Conditional on the vectors in \(I\), apply \eqref{eq:contraction}. For its first term, applying the same inequality on \(I\) with the unit ball gives
\[
 \E\sup_{v\in\mathcal V_I}\|v\|_2
 =\E\sup_{\|w\|_2\le1}\sum_{i\in I}|w^\top e_i|
 \le nL_1+2\sqrt{nT}.
\]
Here \(\E\|\sum_{i\in I}\xi_i e_i\|_2^2\le nT\) by sign independence. For the second term, \(w=\sum_{j\in J}\xi_j e_j\) is independent of the vectors in \(I\). Thus \(\E\sup_{v\in\mathcal V_I}v^\top w=\E\sum_{i\in I}|e_i^\top w|\le nL_1\sqrt{nT}\). Adding both terms and multiplying by four proves the lemma.
\end{proof}

Apply Lemma~\ref{lem:quadratic} under the conditional law with \(L_1=4\sqrt\tau\) and \(T=3a\). By Lemma~\ref{lem:directions}, \(\Ec\|F\|_F^2\le48n^2\tau\). Absorbing half of \(\|\Delta\|_F^2\) in \eqref{eq:joint-projection} and using \eqref{eq:rounding} now gives
\[
 \Ec L(\widehat S(q),S^\star)
 \le 48\tau+4\sinh(\pi/2)\bigl(64\tau+64\sqrt{3\tau a/n}\bigr)
 \lesssim \tau+a\sqrt{B/n}.
\]
Lemma~\ref{lem:sensitivity} preserves this order for \(\widehat S\). Taking the minimum with \eqref{eq:pair} and \(18(1-q)\) proves the upper bound in Theorem~\ref{thm:main}. All implied constants are numerical.

\section{Lower bound for the joint minimax rate}
\label{app:lower}
Throughout this appendix, the estimator may observe \(q\), the support, all masks and all retained feature values. These data determine \(S^0\). We use two priors with a common support of size
\[
 m=\max\{2,\lceil1/B\rceil\},\qquad 1/B\le m\le 2/B,\qquad m\le d .
\]
All active entries have magnitude \(1/\sqrt m\). The remaining coordinates are zero. The conditional law of the masks is therefore independent of all signs under either prior. Let \(K_i\) count the retained active coordinates in column \(i\). Since \(\E K_i=mq\) and \(\Var(K_i)=mq(1-q)\), Cauchy--Schwarz gives
\begin{equation}
 \pi_i=\Pr(K_i>0)\ge \frac{mq}{mq+1-q},\qquad
 b_i=\frac{q}{\pi_i}\le q+\frac{1-q}{m}.
 \label{eq:retained-marginal}
\end{equation}
Under the conditional law each active coordinate in column \(i\) is retained with probability \(b_i\). Write \(n_a=\lceil n/2\rceil\) and \(n_b=\lfloor n/2\rfloor\), so \(2n_an_b/n^2\ge4/9\).

\subsection{Uncertainty in each object}
Use \(n_a\) copies of the positive flat reference vector on the active support. For each remaining column \(j\), draw \(P_j\) independently and uniformly on \([0,1]\). Given \(P_j\), draw its \(m\) signs independently, each positive with probability \(P_j\). Each anchor--object cosine \(\theta_j\) equals the realized average sign of column \(j\). Figure~\ref{fig:hidden-sign} illustrates how copying the anchor spreads the uncertainty across the matrix. Randomizing \(P_j\) also makes the mean sign unknown when few coordinates survive.

\begin{figure}[htbp]
\input{figures/hidden_sign_construction}
\caption{The anchor construction for \(m=n=4\). After observing two positive signs and one negative sign in \(v\), the posterior of its positive-sign probability is \(\mathrm{Beta}(3,2)\). Each highlighted cosine has conditional variance \(3/50\). Repeating the anchor spreads this uncertainty across both cross-group blocks, which together occupy at least \(4/9\) of the matrix for balanced groups.}
\label{fig:hidden-sign}
\end{figure}

Fix the mask of column \(j\), with \(K_j=k\). If \(l\) positive signs are observed, \(P_j\) has posterior distribution \(\mathrm{Beta}(l+1,k-l+1)\), and \(l\) is uniform on \(\{0,\ldots,k\}\) under the prior. Other columns give no information about \(P_j\). For \(t_j=2P_j-1\), averaging the posterior variance \(4(l+1)(k-l+1)/[(k+2)^2(k+3)]\) over \(l\) gives \(2/[3(k+2)]\). Also \(\E(1-t_j^2)=2/3\). By total variance, the mean posterior variance of the realized cosine at this mask is
\[
 \frac{2}{3m^2}\left[(m-k)+\frac{(m-k)^2}{k+2}\right]
 =\frac{2(m+2)}{3m^2}\frac{m-k}{k+2}.
\]
The first term comes from the unseen signs at fixed \(P_j\), and the second from uncertainty about \(P_j\). By \eqref{eq:retained-marginal}, \(\Ec K_j=mb_j\le mq+1\) and \(1-b_j\ge(1-q)/2\). Jensen's inequality for the convex function \((m-k)/(k+2)\), followed by summation over the ordered cross-group entries, yields
\begin{equation}
 R_n(B,q)\ge\frac{4(1-q)}{27(3+mq)}
 \gtrsim (1-q)\min\{1,B/q\}.
 \label{eq:anchor-bound}
\end{equation}
For \(q\ge1/2\) this suffices since \(B/q^2\le4B\). For \(q<1/2\) and \(mq<1\), it already gives a positive absolute constant. We henceforth take \(q<1/2\) and \(mq\ge1\), so \(b_i\le2q\) and \(R_n(B,q)\ge1/(54mq)\).

\subsection{Uncertainty in shared coordinates}
\label{app:two-object}
The second construction makes individual signs uniform and encodes the unknown parameters in their correlations. Let
\[
 x=q\sqrt{mn},\qquad k=\min\{n_a,\lceil x\rceil\},\qquad
 \lambda=\frac{1}{32}\min\{1,k/x\}.
\]
Assign a unit loading \(t_i\in\R^k\) to each object. The first \(n_a\) loadings are coordinate vectors, with the \(k\) choices repeated as evenly as possible. The remaining \(n_b\) loadings have entries \(\varepsilon_{j\ell}/\sqrt k\), with independent uniform bits \(\varepsilon_{j\ell}\in\{-1,1\}\). Write \(T=[t_1,\ldots,t_n]\). Given the bits, draw \(m\) independent centered Gaussian rows with covariance
\[
 \Sigma=(1-\lambda)I+\lambda T^\top T .
\]
Take coordinatewise signs of each row and divide by \(\sqrt m\) to form the active rows of \(U\). This prior satisfies the coordinate-energy bound exactly as in the anchor construction. The loadings specify a distribution on datasets and need not be observed.

\paragraph{Distinguishing one bit.}
Compare two bit arrays differing only in \(\varepsilon_{j\ell}\), and denote the corresponding covariance matrices by \(\Sigma,\Sigma'\). Only row and column \(j\) change. Each anchor with loading equal to coordinate vector \(\ell\) changes that covariance by \(2\lambda/\sqrt k\) in magnitude. There are at most \(2n_a/k\) such anchors. The change for each other nonanchor is \(2\lambda/k\). Hence
\[
 \|\Sigma-\Sigma'\|_F^2
 \le 2\left(\frac{2n_a}{k}\frac{4\lambda^2}{k}
           +(n_b-1)\frac{4\lambda^2}{k^2}\right)
 \le \frac{24\lambda^2 n}{k^2}.
\]
For a given mask, let \(D\) be the set of objects retaining a particular active row, and use subscript \(D\) for the corresponding principal submatrix. Both covariances have eigenvalues at least \(1-\lambda\ge1/2\). The Gaussian relative entropy obeys
\[
 D_{\rm KL}\bigl(\mathcal N(0,\Sigma_D)\,\|\,\mathcal N(0,\Sigma'_D)\bigr)
 \le \frac{\|\Sigma_D-\Sigma'_D\|_F^2}{4(1-\lambda)^2}
 \le \|\Sigma_D-\Sigma'_D\|_F^2 .
\]
Indeed, the divergence is half the first-order Taylor remainder of \(-\log\det\) at \(\Sigma'_D\), whose second derivative along \(A\) is \(\operatorname{tr}(M^{-1}AM^{-1}A)\le\|A\|_F^2/(1-\lambda)^2\) throughout the segment.

Taking signs can only decrease relative entropy. Given the masks, the Gaussian rows are independent, so their divergences add. The conditional mask law is common to the two alternatives. Every changed covariance is off the diagonal, and two distinct objects retain a given active row with conditional probability \(b_i b_j\le4q^2\). Averaging over masks thus bounds the divergence of the two observation laws by
\[
 4mq^2\|\Sigma-\Sigma'\|_F^2\le96\lambda^2x^2/k^2\le96/32^2.
\]
Pinsker's inequality gives total variation at most \(1/2\). Pairing bit arrays that differ at this position, every decision rule makes an error with prior probability at least \(1/4\) on that bit, even if all other bits are given.

\paragraph{From bit errors to matrix loss.}
Let \(G=\E[U^\top U\mid T]\). For every anchor of type \(\ell\) and nonanchor \(j\), the Gaussian sign identity used in \eqref{eq:rounding} gives
\[
 G_{ij}=\varepsilon_{j\ell}\,f,\qquad
 f=\frac{2}{\pi}\arcsin(\lambda/\sqrt k)\ge \frac{2\lambda}{\pi\sqrt k}.
\]
The sign of any estimated entry is a decision rule for this bit, with ties resolved arbitrarily. Each wrong sign costs at least \(f^2\) in squared error. Averaging over bits, Gaussian rows, and conditional masks, the risk for \(G\) is at least \((2n_an_b/n^2) f^2/4\ge f^2/9\). The target \(S^\star\) is a realized Gram matrix. Given \(T\), each entry averages \(m\) independent bounded sign products, so the expected loss between \(G\) and \(S^\star\) is at most \(1/m\). The squared triangle inequality and the Bayes lower bound therefore give
\[
 2R_n(B,q)+2/m\ge f^2/9.
\]
This comparison uses the same observed data for both targets. From \eqref{eq:anchor-bound}, \(1/m\le54R_n(B,q)\) in the current regime. Consequently,
\[
 R_n(B,q)\gtrsim \frac{\lambda^2}{k}
 \gtrsim \min\left\{1,\frac{1}{q\sqrt{mn}},\frac{1}{mq^2}\right\}.
\]
The last inequality follows by considering \(x\le1\), \(1<x\le n_a\), and \(x>n_a\), respectively. Since \(1/m\le B\le2/m\), this is the required overlap contribution. In detail, with \(u=B/q\), \(v=\sqrt{B/n}/q\) and \(w=B/q^2\), use
\[
 \min\{1,w,u+v\}\le\min\{1,u\}+\min\{1,w,v\}.
\]
The first summand is covered by \eqref{eq:anchor-bound} for \(q<1/2\). The second is covered by the sign construction. This proves the lower bound in Theorem~\ref{thm:main}.

\section{Arbitrarily dependent feature indicators}
\label{app:dependent}
Let \(Y=[y_1,\ldots,y_n]\), where \(y_j=z_j/\sqrt{h_j}\) on surviving columns. Orthogonal masking gives \(u_j^\top y_j=\sqrt{h_j}\). Factoring the Gram difference and using \(\|U\|_{\mathrm{op}},\|Y\|_{\mathrm{op}}\le\sqrt n\) yields
\[
 \|S^0-S^\star\|_F
 \le 2\sqrt n\,\|Y-U\|_F.
\]
Moreover, \(\|u_j-y_j\|_2^2=2(1-\sqrt{h_j})\le2(1-h_j)\), while \(\Ec h_j=q/\pi_j\ge q\), with \(\pi_j=\Pr(h_j>0)\). Hence \(\Ec L(S^0,S^\star)\le8(1-q)\). This uses only the marginal retention probability and independence across objects.

For a lower bound, take reference vectors with every coordinate \(1/\sqrt d\). In each of the other objects give the last \(b=\lceil d/2\rceil\) coordinates one common independent uniform sign \(\sigma_j\). Use \(n_a=\lceil n/2\rceil\) references and \(n_b=\lfloor n/2\rfloor\) signed objects. The target has rank at most two and every vector is flat. The true cosine with a reference is \((d-b+b\sigma_j)/d\).

When \(q\ge1/2\), retain only the first block, only the last block, or both, with probabilities \(1-q,1-q,2q-1\), independently across objects. Every column survives and every coordinate has marginal retention \(q\). When \(q<1/2\), retain only the first block or only the last block with probability \(q\) each, and otherwise erase both. Conditional on survival each block alone then has probability \(1/2\). Thus the conditional probability of retaining only the first block is at least \((1-q)/2\) throughout the range. On that event, even an estimator given all masks and retained values has posterior variance \((b/d)^2\ge1/4\) for the signed object's cosine with each reference. Summing these variances over the fraction \(2n_an_b/n^2\ge4/9\) of ordered reference--signed pairs gives the lower bound \((1-q)/18\). The conditional risks for this fixed mask law lower-bound the worst case over \(\mathcal P(q)\).

\section{Deterministic bounds for adversarial erasures}
\label{app:adversarial}
Fix any admissible input and mask. Let \(J_i\) be the set of erased coordinates of object \(i\). Since \(|J_i|\le s\), the discarded energy \(1-h_i\) is at most \(sB\). For a pair \(i,j\), abbreviate \(D=\sqrt{h_i h_j}\), \(T=z_i^\top z_j\), \(\theta=u_i^\top u_j\). Then \(1-D\le sB\) because \(D\) lies between the two observed energies. The identities for the numerator give
\[
 |\theta-T|=\left|\sum_{\ell\in J_i\cup J_j}u_{\ell i}u_{\ell j}\right|
           \le 2sB,\qquad
 |S^0_{ij}-T|=|S^0_{ij}|(1-D)\le sB .
\]
Consequently \(|S^0_{ij}-\theta|\le\min\{2,3sB\}\). Squaring and averaging proves the upper bound, including exact recovery for \(s=0\).

For the lower bound, use \(m=\max\{2,\lceil1/B\rceil\}\) active coordinates, and put \(k=\min\{s,m-1\}\). Every active coordinate has magnitude \(1/\sqrt m\). There are \(n_a=\lceil n/2\rceil\) reference objects and \(n_b=\lfloor n/2\rfloor\) other objects. In the first dataset every active feature is positive. In the second, flip all last \(k\) active signs of each of the \(n_b\) other objects. Both datasets have rank at most two. Erase these same \(k\) coordinates in every column. The mask is fixed in advance, at least one active coordinate remains, and both datasets have exactly the same observed vectors and score matrix. Their target matrices \(S_+,S_-\) differ by \(2k/m\) on each of the \(2n_an_b\) ordered cross-group entries. For any common estimate \(H\), the squared-distance identity about the midpoint gives
\[
 \max_{t\in\{+,-\}} L(H,S_t)\ \ge\
 \frac{\|S_+-S_-\|_F^2}{4n^2}
 =\frac{2n_an_b}{n^2}\left(\frac{k}{m}\right)^2 .
\]
Since \(1/m\ge B/2\) and \((m-1)/m\ge1/2\), we have \(k/m\ge\tfrac12\min\{sB,1\}\). Using \(2n_an_b/n^2\ge4/9\) completes the proof.

\section{Exact recovery on the rank-one subclass}
\label{app:overlap}
Fix a unit vector \(v\) and a mask \(\Omega\) giving positive observed norms. Consider all columns of the form \(u_j=\sigma_j v\), with \(\sigma_j\in\{-1,1\}\). This gives \(S^\star=\sigma\sigma^\top\). Join \(i\) and \(j\) when \(S^0_{ij}\ne0\), and write \(C_1,\ldots,C_K\) for the connected components. The graph depends only on \(v\) and \(\Omega\). Indeed,
\[
 S^0_{ij}=\sigma_i\sigma_j
 \frac{\sum_\ell \omega_{\ell i}\omega_{\ell j}v_\ell^2}{\sqrt{h_i h_j}} .
\]
Every edge therefore reveals the exact relative sign. This reduces the feature-erasure experiment on this subclass to noiseless sign synchronization \citep{cucuringu2015sync}.

\begin{proposition}[Fixed-mask minimax loss at rank one]
For observations \((S^0,\Omega)\), the minimax loss over the column signs is
\[
 \inf_H\sup_{\sigma\in\{-1,1\}^n}
 L\bigl(H(S^0,\Omega),\sigma\sigma^\top\bigr)
 =1-\frac{1}{n^2}\sum_{k=1}^K |C_k|^2.
\]
In particular, exact recovery for every sign assignment is possible if and only if the graph is connected.
\end{proposition}
\begin{proof}
Within a component, multiplying edge signs along any path recovers the product of the two endpoint signs. Use these products within components and set entries between components to zero. The loss is exactly the fraction of ordered pairs in different components. For the reverse bound, give the column signs an independent uniform prior. Flipping all signs in any one component preserves the entire observation and reverses each sign product from that component to another. Every cross-component entry thus has posterior mean zero and variance one. Summing these variances gives the same lower bound.
\end{proof}

\paragraph{Exponential decay with the number of objects.}
Under the random-erasure model, let \(m=|\operatorname{supp}(v)|\) and assume \(0<q<1\). The graph estimator above satisfies
\[
 \Ec L\ \le\ \frac{n-1}{n}\,
 \frac{1-q^2}{1+(m-1)q^2}\,(1-q^2)^{n-2}.
\]
For a fixed pair, the count of shared active coordinates has mean \(mq^2\) and variance \(mq^2(1-q^2)\) by pairwise independence. Cauchy--Schwarz bounds its probability of being positive below by \(mq^2/(1+(m-1)q^2)\). Conditioning on survival can only increase this probability, since overlap implies both endpoints survive and other columns are independent. If the two surviving endpoints have disjoint supports after masking, select one retained active coordinate from each. Each remaining object retains both selected coordinates with conditional probability at least \(q^2\), independently across objects. Any such object joins the endpoints by a path of length two. Multiplying the two failure bounds and averaging over pairs proves the claim. When \(q=1\) the loss is zero.
\end{document}